\documentclass[a4paper]{article}

\usepackage{amsmath,amstext,amsgen,amsbsy,amsopn,amsfonts,amssymb}
\usepackage{easybmat}
\usepackage{graphics}
\usepackage[pdftex]{graphicx}
\usepackage{epsfig}
\usepackage{amsthm}
\usepackage{bm}
\usepackage{algorithm}
\usepackage{algorithmic}

\usepackage{wrapfig}
\usepackage{esvect}
\usepackage{multirow}
\usepackage{array}
\usepackage{cite}
\usepackage{hyperref}
\usepackage{fancyvrb}
\usepackage{caption} 
\usepackage{xcolor}

\begin{document}
\large
\title{\textbf{External Knowledge Augmented Anomaly Detection}}
\author{
Ryan Berry$^{\dag\P}$, Haiping Xu$^{\dag\P}$
,  Donghui Yan$^{\ddag\P}$
\\[0.10in]
$^\dag$Computer and Information Science\\
$^\ddag$Mathematics, $^\P$Program in Data Science\\[0.08in]
University of Massachusetts, Dartmouth, MA\\[0.08in]
}

\date{\today}
\maketitle 
\normalsize

\begin{abstract}
\noindent
Anomaly detection is an important problem in pattern classification and data mining. It is often an essential part of 
many business operations and mission-critical tasks. As the data scales in size and complexity, it is becoming 
increasingly challenging. Instead of attempting to learn about the underlying data distribution, we 
tackle the problem by examining the locality of data points. Our random projection forests based approach can
efficiently learn about the local neighborhood of data points for anomaly detection. One aspect often missing in the 
literature is the use of external knowledge to help anomaly detection. For a long running system, those historically 
detected anomaly instances often become an important source of knowledge. Also it is possible to stitch additional 
features from external data or to generate additional features that reflect our meta knowledge in terms of probability
ranges. Such different forms of knowledge leads to additional information that we can leverage to construct anomaly 
detection algorithms. Experiments show that these additional information substantially improves anomaly detection. 
\end{abstract}

\section{Introduction}
\label{section:introduction}
Anomalies are loosely defined as something unusual and the occurrence of anomalies is prevalent in a wide variety of real world applications. 
When it comes to operations that rely on large quantities of data, such as disease detection in hospitals, unmanned 
vehicle operation in the navy, or bot detection on secure servers, the integrity of the data is of the utmost importance. 
If unusual information such as anomalies are present in the data being used for these procedures, the entire procedure 
is in jeopardy of failing or producing false results. For this reason, 
anomaly detection \cite{NassifTalib2021, RuffDietterich2021, ErhanNdubuaku2021} becomes an important problem in pattern 
classification and data mining. It is often an essential part of many business operations and mission-critical tasks. 
\\
\\
Naturally, to guarantee success, anomaly detection systems need to be as accurate as possible. The process behind 
detecting anomalies has improved by leaps and bounds with the introduction of more powerful computers and, more 
recently, machine learning, but it is in no way a perfected art. As the data scales in size and complexity, the task of 
anomaly detection becomes increasingly challenging. Instead of attempting to learn about the underlying data distribution, 
a number of existing algorithms are based on k-nearest neighbor (kNN) search, and have demonstrated their effectiveness 
for anomaly detection \cite{RamaswamyRastogiShim2000,AngiulliPizzu2002,ChandolaBK2009}. Indeed kNN search 
forms the basic building block of our proposed algorithm, due also partially to the computational efficiency of 
a recently proposed kNN search algorithm \cite{rpForestsArXiv2018} and its ability to follow the underlying geometry of data, 
e.g., low-dimensional manifolds residing in a high dimensional ambient data space. 
\\
\\
In practice, anomaly detection algorithms are often deployed over long-period of time. This would make it possible 
to take advantage of knowledge or analytics derived from historical anomaly instances or understanding of   
what constitutes ``norm" instances. Indeed it has been proposed to analyze the collected system logs to assist 
understanding of the anomalies \cite{XuHuangJordan2009}. However, work has not been done to explicitly use the 
derived analytics to help design anomaly detection algorithms. Meanwhile, with the emergence of big data, it is increasingly 
often that information entailed from other data sources (i.e., external data) can substantially complement the data 
under study. How to effectively leverage such information has become a promising area of research given their 
ubiquitous presence in the real world. It will be highly desirable to enhance anomaly detection using such information. 
In this work, we consider three different types of knowledge or information and study how to leverage them for 
improved anomaly detection.
\\
\\
The remainder of this paper is organized as follows. In Section~\ref{section:extKnowledge}, we describe three different 
forms of external knowledge to leverage for anomaly detection. This is following by a description of our proposed algorithm 
in Section \ref{section:method}. In Section~\ref{section:experiments}, we present experimental results on a wide collection 
of real datasets. Finally, we conclude in Section~\ref{section:conclusions}.  
\section{Identifying external knowledge}
\label{section:extKnowledge}
External knowledge refers to any sort of information that is outside of the data in its original form. Rather than 
attempting to identify domain specific knowledge, we aim to identify general information that would be applicable 
for a wide variety of applications. While we are still exploring more types of external knowledge, our preliminary 
studies look at three different types of knowledge to enhance the data under study: 1) creating databases of 
historical anomalies or ``normal" points; 2) introducing probability ranges to some important existing features; and 
3) appending extra features from external data using fuzzy join. We will describe each of these in the sequel. 
\subsection{Database of past anomalies or generic points}
\label{section:pastAnomaly}
The first form of knowledge that we consider is the creation of historical entry databases for use with a system that 
operates over long time span. In this situation, information is constantly being accrued, such as measuring weather 
conditions while boating or monitoring communications to and from your computer. Since storage is limited, the 
systems typically only have access to the most recent data that has been collected. Unfortunately, this means that 
there exists a huge number of historical points that have passed through the system and are no longer being utilized.
\\
\\
Rather than just throwing this information away, we aimed to take any previously seen anomalies and save them 
into a permeant database. The goal was for the database to work almost as a wanted poster, making it easier for 
an anomaly detection system to recognize any new anomalies that come in. As the number of instances increased 
in the historical anomaly database, the system became better at identifying anomalies. 
The idea of adding historical instances resembles that of semi-supervised learning \cite{XingNgJordanRussell2002, Zhu2008}
in the sense that labelled data are added. 
The difference is that, here labelled data is a result of accumulating historical instances.   
\\
\\
However, it may happen 
that gradually the detection system might start to falsely flag more normal points as being anomalies when the proportion
of historical anomaly instances becomes large. This is because, as 
more anomaly instances fill in the data space, the distance between ``normal" instances and some of the historical 
anomalies starts decreasing, until at certain point, a ``normal" instance becomes so close to some anomaly instances that 
it would be mistaken as an anomaly.    
\\
\\
To counteract the false anomaly flags, we introduced a second table containing representative ``normal" instances 
for the types of data we expect to see. Unlike the historical anomaly table, we kept the size of the generic point table 
static, only containing enough information to properly identify each cluster in the dataset. While this does not have any 
major effect on the anomaly detection rate, it did help combat the issue we were facing with false flagging.
\subsection{New features based on probability ranges}
\label{section:probRanges}
While the knowledge discussed in Section~\ref{section:pastAnomaly} is in the form of additional ``labelled" instances, 
other forms of knowledge can be conceived in an orthogonal direction, i.e., to generate or obtain additional features.
Indeed the second form of knowledge considers meta knowledge we know about individual features. If a certain feature 
is known to be important, then we can append an additional column to the original data with the value of the column 
being indicative for the associated outcome or class label. 
\\
\\
This is inspired by practices in the medical field, it is common to use ranges to judge how healthy someone is. For 
example, when looking at cholesterol levels, someone with a reading between 200 and 239 would be considered 
at risk while anything over 240 is dangerous. By converting these labels into the likelihood that a number is an 
anomaly, such as saying anyone with cholesterol levels between 200 and 239 is 10\% more likely to be an anomaly, 
and append such likelihood as an additional column to the original data, we can further refine the decision boundary 
that our detection systems are using to assign flags. 
\\
\\
A related idea was explored in \cite{deepTacoma2019}, where some grouping property is "softly" enforced by adding 
an extra column as group identifier over tissue image instances that ``look" similar. Also in \cite{mfTacoma2021}, features 
encoding the low-dimensional manifolds are extracted by an auto-encoder and appended to the original data. In both 
cases, remarkable improvements are achieved for the classification of tissue images. As more features receive these 
types of ranges and appended to the original data, an improved overall accuracy of the detection system can be expected. 
\subsection{Additional features brought in with fuzzy join}
\label{section:fuzzyJoin}
\begin{figure}[h]
\centering
\begin{center}
\hspace{0cm}
\includegraphics[scale=0.36, clip]{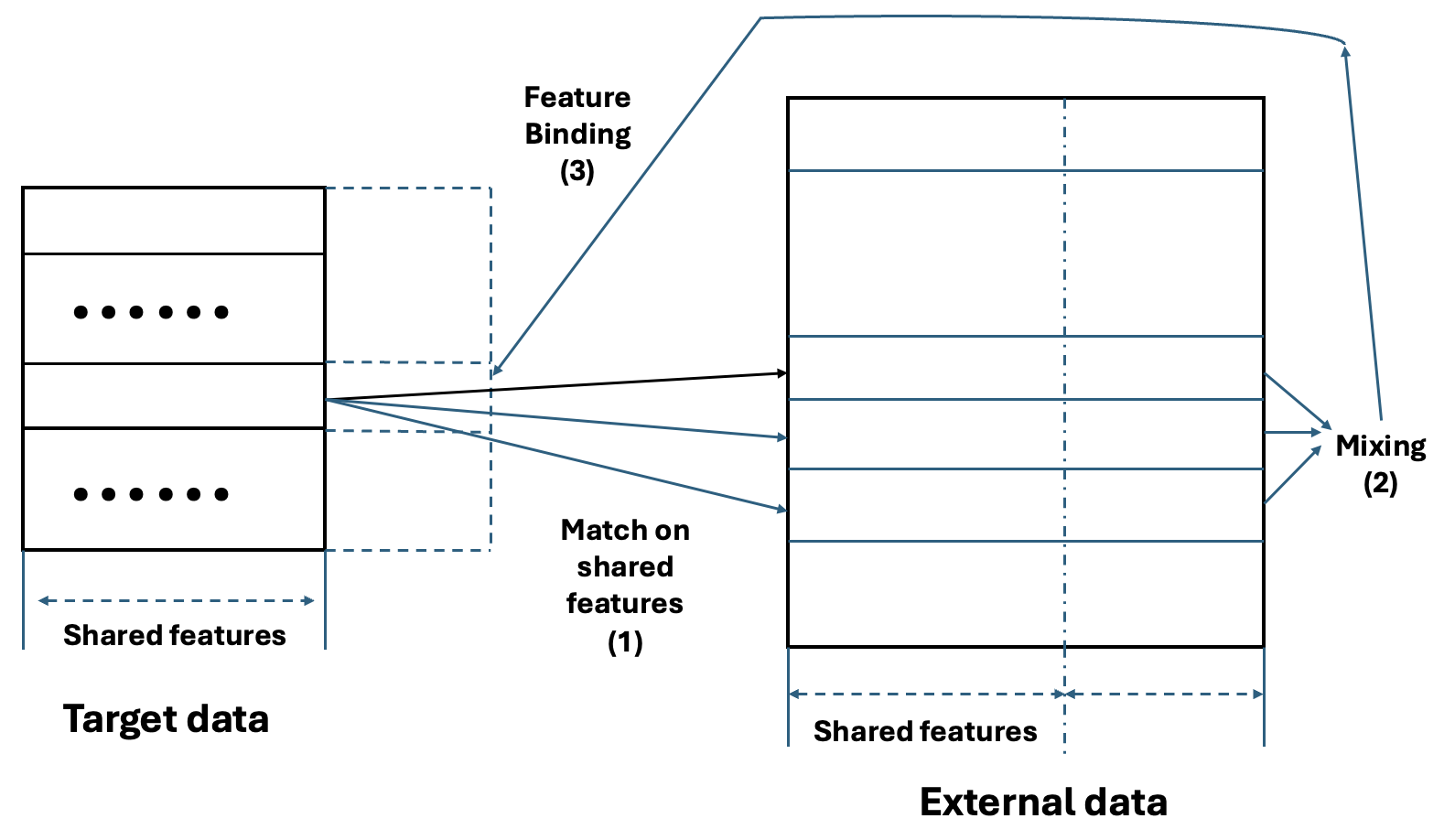}
\end{center}
\caption{\it Illustration of fuzzy join. There are three steps involved: 1) matching of rows in external data over the 
shared features;  2) Mixing of matched rows (a simple choice is averaging of respective columns; 3) Appending
the pos-mixing columns from the external data to the target data. }  
\label{figure:fuzzyJoin}
\end{figure}

 We consider a setting where the external data and the data under study share some common columns. This 
 represents a broad class of data seen in the real world. Suppose there are multiple organizations with each 
 providing one type of services to its customers. Naturally each organization needs to maintain information 
 about its customers. It is easy to imagine that, if one can gather information about different aspects from 
 different datasets, then one would have a much more comprehensive understanding about any individual or 
 entity of interest thus better ability in anomaly detection. 
\\
\\
This becomes an additional form of knowledge while dealing with small data. While it is also about adding 
new features to the original data, the source that produce such features is different (of course the idea is 
also different). When working with a limited 
amount of information, it is hard for an anomaly detection system to develop patterns between the anomalous 
points, ultimately leading to poor detection accuracy. To combat this, we use a method called fuzzy join to 
appends related features from external data to our current data. Similar as the Join operation in database 
management systems (DBMS) \cite{Ullman1982}, fuzzy join relies on shared features or columns to link up 
two or more different datasets. 
\\
\\
In the above discussion, those shared columns about customer profile would become the ``key" linking datasets 
from multiple organizations.  As the name fuzzy implies, the ``key" in each dataset do not need to be exact 
duplicates of each other. Instead, each row in the original data finds the closest rows in the external data 
based on the value between their shared features. The values of any new features are then ``mixed" out
of the external rows and appended to the row in the original data. An easy choice of ``mixing" is simply to
take the averages. Figure~\ref{figure:fuzzyJoin}, adopted from \cite{FuzzyJoin2026}, illustrates the idea of 
fuzzy join. 
\\
\\
Fuzzy join is especially useful for stitching together multiple isolated datasets regarding the same individual or entity, 
such as 
credit card records and bills from multiple different banks or businesses. In general, the increased knowledge base 
would improve the ability of the system to differentiate between anomaly and normal points across the board. 
\section{Description of algorithms}
\label{section:method}
Many algorithms have been proposed for anomaly detection over the last decades, e.g., \cite{PatchaPark2007,SysMLSVM,ChandolaBK2009,AkogluTongKoutran2015,rcForest2016,YuQWLL2016} and 
references therein. We adopt 
k-nearest neighbor (kNN) based approach for anomaly detection, due to its success in a number of applications 
\cite{RamaswamyRastogiShim2000,AngiulliPizzu2002,ChandolaBK2009}. 
Once the kNNs of a data point is found, we can calculate its kNN distance defined as its distance 
to the k\textsuperscript{th} nearest neighbor. From the kNN distance of all individual data points, we can estimate 
their average and standard deviation. Those data points with a kNN distance much larger than the average (e.g., 
two standard deviations larger) are determined as anomalies, as that means such data points lie far away from 
their neighbors hence likely to be anomalies or outliers. 
\\
\\
Our kNN search is based on Random Projection Forests (rpForests) \cite{rpForestsArXiv2018}. Since anomalies are 
not limited to a specific field, we chose to use a base anomaly detection method that could adapt to a wide variety of 
domains. Regardless of the size or complexity of the original dataset, the trees in rpForests can break the data points 
into small sized chunks that still maintain the overall dataset's spatial information. This feature of rpForests means that 
we can compare the effectiveness of anomaly detection on a wide variety of datasets with different feature types and 
dimensions, even those with very high dimensionality, by comparing points within their neighborhoods. 
\\
\\
Next, we will describe rpForests and fuzzy join in Section~\ref{section:knnRPF} and Section~\ref{section:fuzzyJoin}, 
respectively.
\subsection{kNN search by Random projection forests}
\label{section:knnRPF}
Random Projection Forests (rpForests) \cite{rpForestsArXiv2018} is adopted for fast kNN search. {\it rpForsts} is known 
to adapt the search along the geometry of the data, i.e., follow the low-dimensional manifolds, thus can effectively handle 
complex and high dimensional data, and readily addresses the issue of sensitivity to distances caused by kNN search. 
\begin{figure}[h]
\centering
\begin{center}
\hspace{0cm}
\includegraphics[scale=0.28, clip]{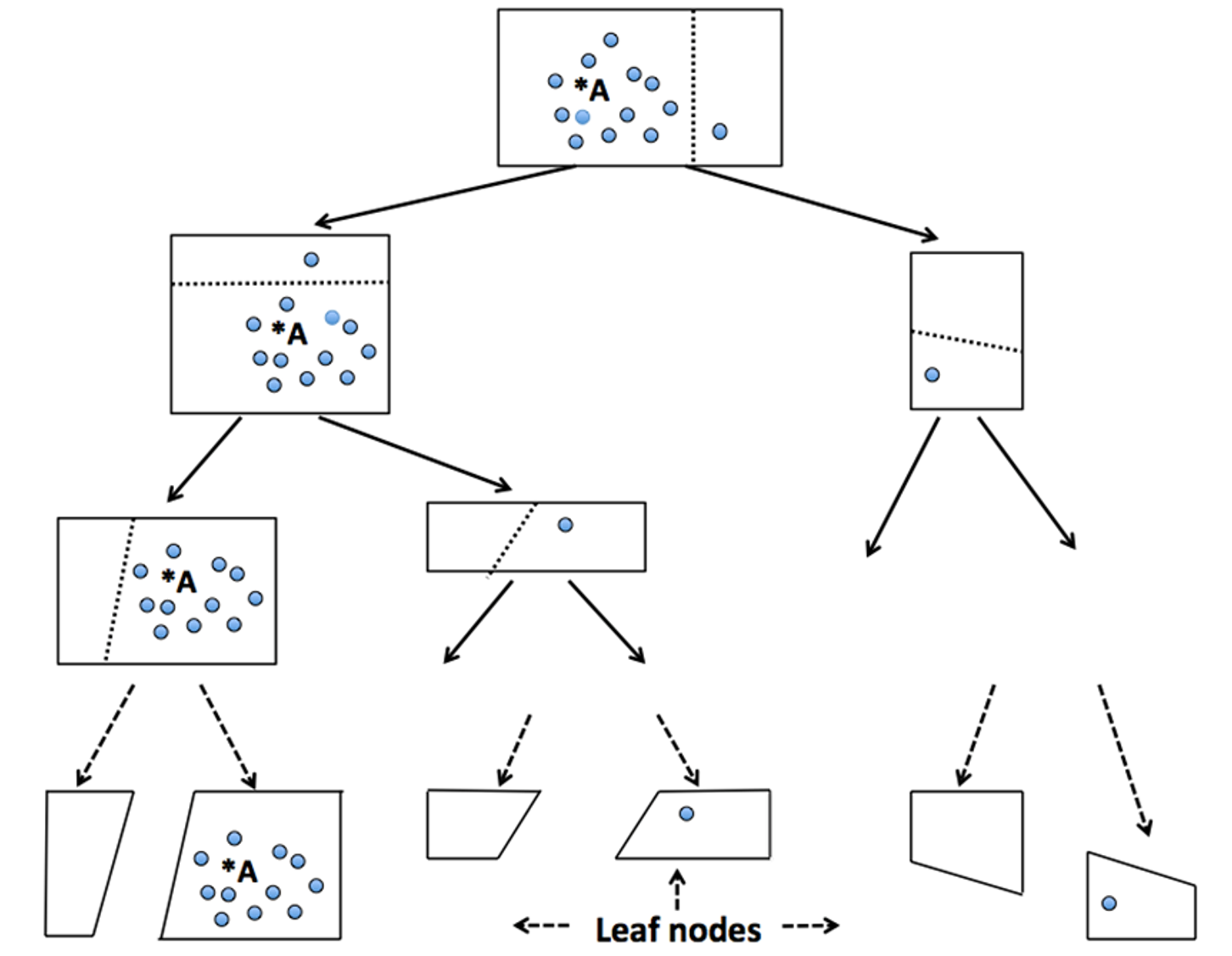}
\end{center}
\caption{\it Illustration of a single tree in the random projection forests.  }  
\label{figure:rpForestIllustrate}
\end{figure}
\\
\\
Our description of {\it rpForests} is based on \cite{rpForestsArXiv2018}. {\it rpForests} is an ensemble of random 
projection trees (rpTrees) \cite{RPTree}. {\it rpForests} 
combines the power of ensemble methods \cite{Bagging,RF,Adaboost,netflix2012} and the flexibility of trees. It can 
be computed very efficiently with a log-linear (i.e., $O(n\log(n))$) average complexity for growth and $O(\log(n))$ for 
search where $n$ is the number of data points. The computation can speed up by taking advantage of the multi-core 
or parallel computing machinery. The locality-preserving property of {\it rpForests} allows it to find kNNs very effectively.
\\
\\
Each tree in {\it rpForests} is an rpTree, and Figure~\ref{figure:rpForestIllustrate} is an illustration. The growth of an 
rpTree follows a recursive procedure. It starts by treating 
the entire data as the root node and then split it into two child nodes according to a randomized splitting rule. On 
each child node, the same splitting procedure applies recursively until some stopping criterion is met, e.g., the 
node becomes too small (i.e., contains too few data points). When splitting a tree node $W$, a direction 
$\stackrel{\rightharpoonup}{r}$ is randomly chosen, and then all the data points in $W$ is projected along 
$\stackrel{\rightharpoonup}{r}$. A popular choice is to split $W$ by the median of the projections 
$W_{\stackrel{\rightharpoonup}{r}}$ (which is the set of projection of each point in set $W$ along direction 
$\stackrel{\rightharpoonup}{r}$). 
\\
\\
Once {\it rpForests} is built, we can perform kNN search efficiently. Given a query point $x$, we first let $x$
traverse through each tree in {\it rpForests} until it reaches a leaf node. Then we collect all the data points in such leaf nodes, 
and report the k points nearest to $x$ among this collection as the k-nearest neighbors of $x$. For a more detailed
description of kNN search by {\it rpForests}, please refer to \cite{rpForestsArXiv2018}.
\subsection{The fuzzy join algorithm}
\label{section:fuzzyJoin}
Fuzzy join is implemented by two steps. The first step is to find `best' matches for each record in the data under study using the 
shared columns with the external data. As there might be multiple instances that are equally good matches and also noises in 
the data might change the relative order of match, a number of top matches (instead of a single `best' match) are found.
\\
\\
The top matches are found by kNN search as the k nearest neighbors, which are then averaged to form the complementary 
columns to be appended to the original data. Let $\tilde{f}_1, ..., \tilde{f}_q$ be the set of complementary 
features present in the external but not original data. Consider an instance $x$ in the original data. Let its $K$ 
top matches from the external data be $x_1,...,x_K$. Let $x(f)$ denote the value of point $x$ on feature $f$. Then the value 
of $x$ on complementary feature $\tilde{f}_i, i=1,...,q$ is given by 
\begin{equation*}
\mu_{\tilde{f}_i } = \frac{1}{K} \sum_{j=1}^K x_j \left( \tilde{f}_i \right ).
\end{equation*}
\\
For a detailed algorithmic description of fuzzy join, please refer to \cite{FuzzyJoin2026}.
\section{Experiments}
\label{section:experiments}
We carry out experiments on benchmark datasets, taken from the UC Irvine Machine Learning Repository \cite{UCI}.
A summary of the datasets is shown in Table~\ref{table:datasets}.
\begin{table}[htb]
\begin{center}
\setlength{\extrarowheight}{2pt}
\begin{tabular}{r|rr}
\hline
Dataset                 			& Features     	&  \#Instances  \\
\hline
Yeast						& 8	       &1484        \\
Parkinsons					&22		& 197\\
Glass Identification 				&9		&214\\
Wisconsin Breast Cancer			&30		&569   \\	
Connectionist Bench				&60		&208 \\	
Steel Plate Faults				&27		&1941\\	
Wheat Kernels					&15		&314\\	
Ionosphere					&34		&351\\
Concrete Strength				&8		&1030\\
Red Wine Quality				&11		&1599\\
Cement						&7	     	&103\\
\hline
\end{tabular}
\end{center}
\caption{A summary of datasets used in experiments.} 
\label{table:datasets}
\end{table}
\\
Two metrics are used in our performance evaluations. One is the {\it anomaly detection rate}, defined as
the percentage of anomalies detected by the algorithm. The other is the {\it overall accuracy} in detection, 
defined as the percentage of instances that are correctly reported either as an anomaly or normal out of all
instances examined.
\\
\\
The anomaly points are generated as follows. First we check if there are already data points classified as anomalies 
within the dataset using their pre-labelled classes (such as an unknown class). If there are already anomalous 
points then they are used as the base set, but if there are none then a random sampling from each of the different 
classes in the dataset to use as a base. From this base, new points are generated by adding noise to the sampled 
entries. The generation of a new entry happens in three steps. First, a random feature is used to introduce noise to. 
Only numerical features are considered for this step. Next, the feature is altered by a random value up to a max of 
one standard deviation. Lastly, the newly created entry is checked if it belongs to any of the different classes in the 
database. If it is an outlier for all of the classes, it will be saved to the list of anomalies.
\\
\\
There are two things to note. First, when a new entry is checked if it is an outlier to all classes, the entire dataset 
is used to compare the new entry's distance to the center of each cluster with all of the other points that are in that 
cluster. Second, the list of anomalies is saved after generating them so that all tests can be done with the same list.
\\
\\
For the rest of this section, we will report experimental results for all three different types of external knowledge.
\subsection{Results on adding historical anomalies}
\label{section:histAnomaly}
\begin{figure}[h]
\centering
\begin{center}
\hspace{0cm}
\includegraphics[scale=0.21, clip]{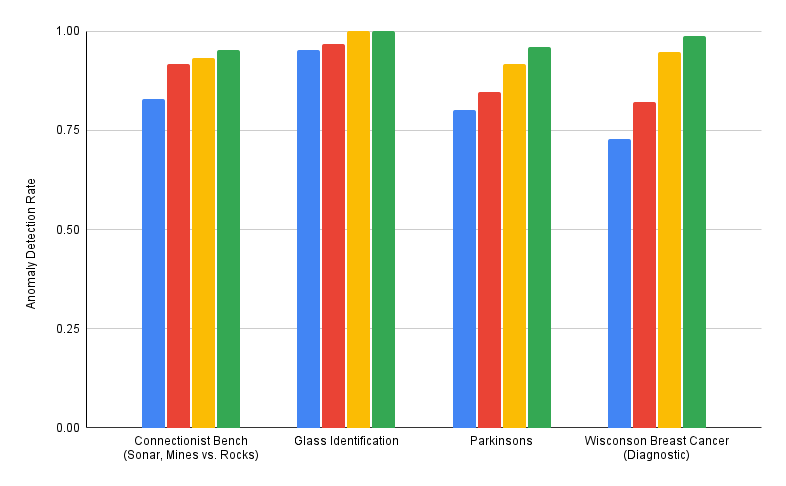}
\includegraphics[scale=0.21, clip]{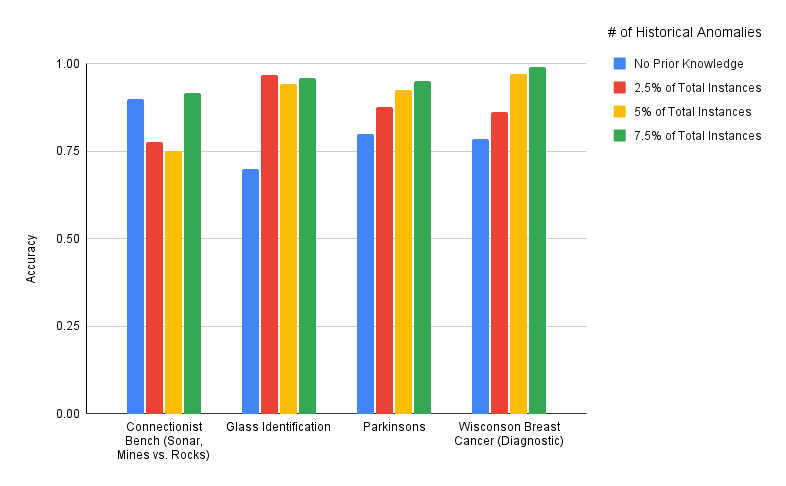}
\end{center}
\caption{\it Historical anomalies as external knowledge.  }  
\label{figure:pastAnomaly}
\end{figure}
\begin{figure}[h]
\centering
\begin{center}
\hspace{0cm}
\includegraphics[scale=0.21, clip]{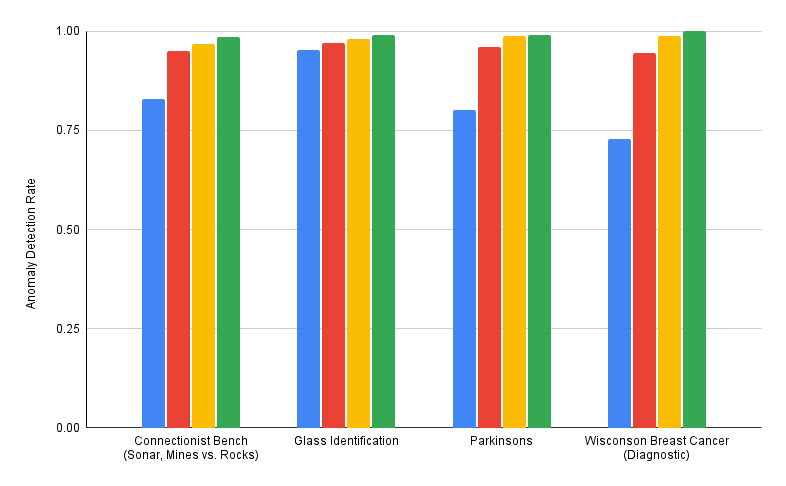}
\includegraphics[scale=0.21, clip]{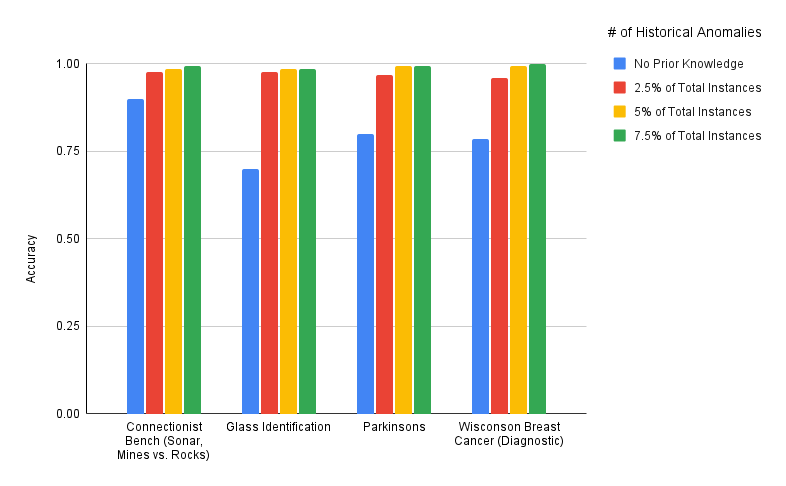}
\end{center}
\caption{\it Both historical anomalies and historical ``normal" instances as external knowledge. }  
\label{figure:genericPoints}
\end{figure}

\noindent
Figure~\ref{figure:pastAnomaly} shows the effect of adding historical anomalies. It can be seen for all the datasets, 
except the Connectionist Bench data, historical anomalies help improve the detection rate and the overall accuracy,
even with a small percentage (like 2.5\%) of anomaly instances. 
In general, increasing the proportion of historical anomalies leads to increased detection while maintaining a high level
of accuracy. 
\\
\\
The historical anomalies can be viewed as adding labelled data in anomaly detection, and they represent only negative 
side of the data. With this in mind, it is natural to also add positive side of the data, that is, historical ``normal" data. 
Indeed, that helps in both detection rate and overall accuracy as shown in Figure~\ref{figure:genericPoints} where both 
historical anomalies and normal instances are introduced in the data. Moreover, increasing such instances leads to both 
higher detection rates and better overall accuracies. 
\\
\\
It is interesting to note that this strategy of adding mixed anomaly 
and positive instances outperforms that of adding anomaly instances alone, even with the same total percentage of added 
instances. We attribute this to the fact that anomaly detection is fundamentally a task of detecting the class boundary 
(normal vs anomaly). The contribution of individual instances in identifying the class boundary really depends on their 
relative location to the boundary \cite{SinghNowarkZhu2009, YanTMA2024, ZhouYan2025}---having labelled instances 
from a single class merely tells partial information like ``the boundary would start at least from certain location" (in terms 
of the class of added instances) while instances from several classes would give some two or more sided bounding 
information like ``the boundary would start at least from a certain location and not exceeding some other location" thus 
expected to be more helpful.     
\subsection{Results on new features by probability ranges}
\label{section:featProb}
\begin{figure}[h]
\centering
\begin{center}
\hspace{0cm}
\includegraphics[scale=0.21, clip]{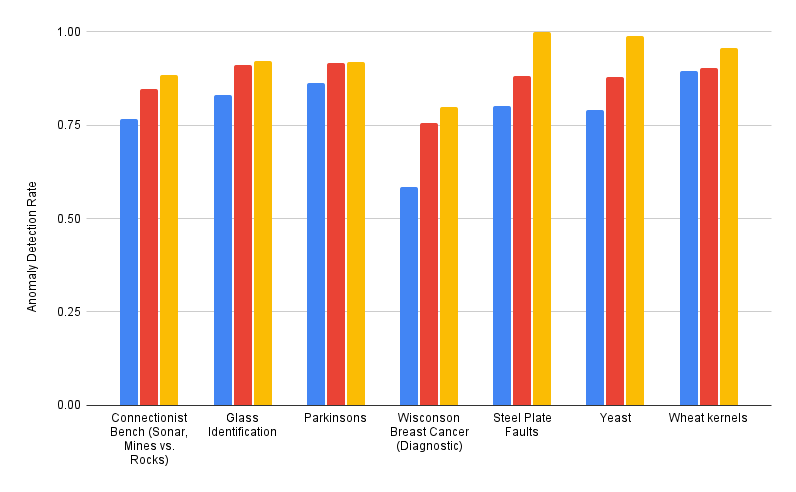}
\includegraphics[scale=0.21, clip]{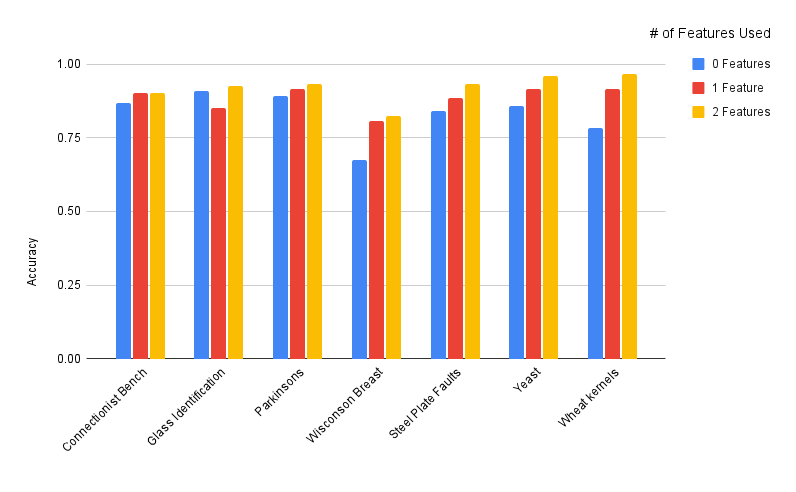}
\end{center}
\caption{\it New features by probability ranges as external knowledge.   }  
\label{figure:probRanges}
\end{figure}

The next experiment aims at introducing new features based on probability ranges on some salient columns. A salient 
or influential feature, like the cholesterol level discussed in Section~\ref{section:probRanges}, is picked and then a 
probability is estimated by the distance of a point to the centroid of normal instances. A larger distance is attached with a higher 
probability of being an anomaly and the value of probability of all the instances is formed as an extra column to be 
appended to the original data. Figure~\ref{figure:probRanges} shows that adding probability range features improves 
the detection rate and the overall accuracy. More such features leads to higher improvement, however, the improvement
diminishes as more new features are introduced.   
\subsection{Results on new features brought in by fuzzy join}
\label{section:featProb}
\begin{figure}[h]
\centering
\begin{center}
\hspace{0cm}
\includegraphics[scale=0.21, clip]{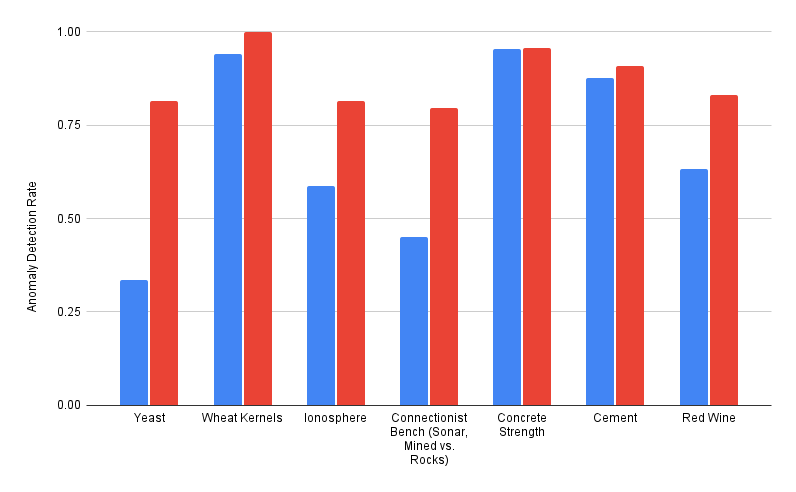}
\includegraphics[scale=0.21, clip]{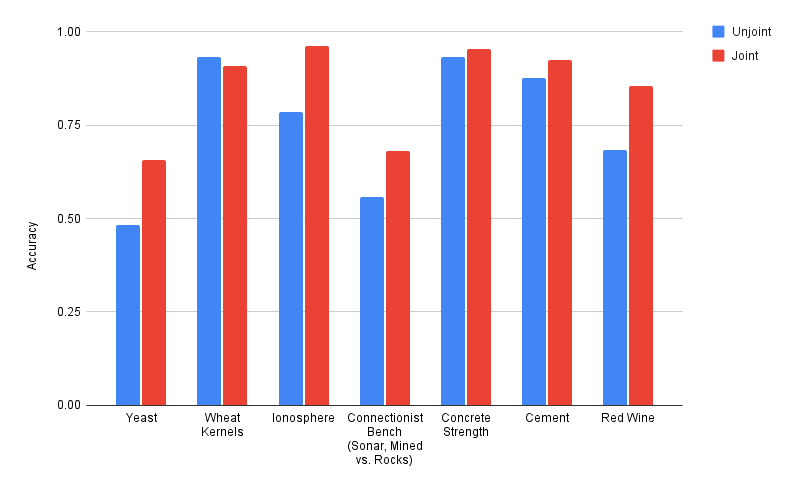}
\end{center}
\caption{\it New features from external data by fuzzy join. }  
\label{figure:FeatureFuzzyJoin}
\end{figure}

For each dataset in the experiment, we would split the entire set of the original data into an external dataset and the 
rest as the data under study with each using a different subset of features with overlap. Now, we will perform anomaly 
detection on the study data. The external data is used to bring in additional features to the study data so that anomaly 
detection can be improved. 
\\
\\
Figure~\ref{figure:FeatureFuzzyJoin} shows that, for all the datasets experimented, fuzzy join to stitch in additional 
features from external data helps improve both detection rate and overall accuracy. The extent of improvements varies
on different datasets. Our observation is that the amount of improvement depends on the quality of fuzzy join, how
informative the set of additional features are, and how well the anomaly detection is before fuzzy join, consistent with
theoretical insights described in \cite{FuzzyJoin2026}.
\section{Conclusions}
\label{section:conclusions}
We have proposed three different forms of knowledge to leverage for anomaly detection. This includes knowledge 
in the form of historical anomaly and ``normal" instances to be added to the data under study, knowledge in the form 
of additional indicative columns associated with some salient features, knowledge in the form of additional features 
to be obtained from external data by fuzzy join. Improved anomaly detection is achieved with information from additional 
data instances or columns. The effectiveness of our approach is demonstrated by experiments on a wide range of 
benchmark datasets.  
Given the ubiquitous presence of the three proposed forms of knowledge in the real world, our approach is expected 
to be widely applicable in practice. 
\\
\\
A number of possible extensions can be considered for future work. Note that as we examine knowledge generated from 
individual features in Section~\ref{section:probRanges}, one natural generalization would be to produce a new feature out
of multiple features if that applies. Also one may consider features that would associate multiple instances, e.g.,  
the grouping information of instances as a new feature \cite{deepTacoma2019}. 
Additionally, one can explore those global information learnable from the data, e.g., low-dimensional manifold information, 
and use that as a regularizer \cite{OsherShiZhu2017} or representable new features \cite{mfTacoma2021}. Of course, in 
the case of regularizer, one needs to reformulate the anomaly detection problem so that the regularizer can be incorporated. 
An even more general possibility is to rely on deep neural network \cite{HintonSalakhutdinov2006, GoodfellowBengioC2016} 
to learn some deep representation of the original data and use that as new features, a simple example is \cite{mfTacoma2021} 
where the deep neural network is an auto-encoder. However, the challenge is to figure out a suitable loss function to 
incorporate external knowledge and also have a sizable data sample to allow deep learning to run properly.  
\section{Acknowledgements}
Work by DY and HX is partially supported by the Office of Naval Research (ONR) Grant, MUST IV (00014-23-1-2141), 
University of Massachusetts Dartmouth.

\end{document}